\documentclass[runningheads]{llncs}
\usepackage[T1]{fontenc}
\usepackage{float}
\usepackage{algorithm}
\usepackage{algorithmic}
\usepackage{placeins}
\usepackage{graphicx}
\usepackage[utf8]{inputenc}
\usepackage{booktabs}
\usepackage{amssymb, amsmath}
\usepackage{tabularx}
\usepackage{comment}
\usepackage{subcaption}
\usepackage[dvipsnames]{xcolor} 
\usepackage{xcolor}
\usepackage{caption}
\usepackage{subcaption}

\usepackage{tikz}
\usetikzlibrary{positioning,arrows.meta,calc,fit,backgrounds,shapes.geometric}

\usepackage{pgfplots}
\usepackage{pgfplotstable}
\pgfplotsset{compat=1.18}
\usepgfplotslibrary{groupplots}

\usepackage{xspace} 

\newcommand{\etal}{\textit{et al.}\xspace}

\newcommand{\authorcheck}[1]{}

\begin{document}
\raggedbottom
\title{Understanding how Island Connectivity Effects Lineage in Evolutionary Quantum Circuit Search}
\titlerunning{Understanding Island Connectivity}

\author{Devroop Kar\inst{1}, Ryan Vogt\inst{1}, Travis Desell\inst{1}}

\authorrunning{Kar et al.}

\institute{Golisano College of Computing and Information Sciences, \\ Rochester Institute of Technology, Rochester, NY 14623, USA \\
\email{\{dk7405,rhvvcs,tjdvse\}@rit.edu}\\
}

\maketitle              
\begin{abstract}

Island models distribute evolutionary search across subpopulations, and the connections between islands can affect diversity and convergence. How these connections shape the search for quantum circuits whose parameters must be trained remains unclear. We study island topology in EXAQC, an asynchronous neuroevolution framework that jointly optimizes variational quantum circuit structures and their parameters. We compare fully connected, ring, star, mesh, tree, and random topologies across four UCI datasets, two image classification datasets, and five reinforcement learning environments. The topology determines which islands can supply parents for crossover and which can repopulate an extinct island. By tracing genome ancestry, we find that under full connectivity, descendants of a new global best reach half of the islands in the fewest insertions. Sparser topologies slow this spread, and the star routes cross-island parent selection through its hub. Within the evaluation budgets tested, we detect no statistically significant differences in final fitness across topologies. When an island goes extinct during a child's training, that evaluation can become stale. Stale evaluations account for about 2\% of evaluated children on UCI tasks, 29\% on image tasks, and 18\% in reinforcement learning, where they consume about 22\% of training time. These results motivate studying how lineage spread affects population diversity and designing extinction policies that account for evaluations still in progress.


\end{abstract}

\section{Introduction}
\label{sec:introduction}

Variational quantum circuits (VQCs) combine a discrete circuit architecture with trainable continuous parameters. Their performance depends on the choice, placement, and depth of gates, which affect expressiveness and trainability~\cite{sim2019expressibility,hubregtsen2021evaluation,mcclean2018barren,cerezo2021cost}. Quantum architecture search automates these choices~\cite{du2022quantum,lourens2023hierarchical}, and evolutionary methods can optimize circuit structure while inheriting and refining parameters~\cite{ding2022evolutionary,giovagnoli2023qneat,li2023eqnas}. EXAQC~\cite{kar2026evolutionary} distributes this search across asynchronously evaluated island populations. Building on EXAMM~\cite{ororbia2019examm,thakur2023efficient}, it trains offspring before selection and periodically clears poorly performing islands, which are then repopulated using another island's genomes. Unlike conventional migration by copying individuals, information exchange occurs through inter-island crossover and through the parent populations used during repopulation. Connection topology therefore constrains two routes of information exchange. A dense graph offers broad access to parents and strong reseeding populations, whereas sparse graphs restrict these choices to local neighborhoods. These restrictions can change the balance between lineage propagation and population diversity. Prior island-model research establishes that connectivity and information-sharing policies can affect evolutionary search~\cite{Whitley2015The,DaSilveira2023On,Abdi2023On}. Their consequences require evaluation in EXAQC because each offspring evaluation includes training and evaluations finish asynchronously. An island may be cleared while its offspring are still training, making the returned evaluations stale.

We investigate how connectivity relates to both search quality and search dynamics in evolutionary quantum circuit search. We compare fully connected, ring, star, mesh, tree, and random topologies across four classification datasets. two image datasets and five reinforcement learning environments. Our contributions are:
\begin{enumerate}
  \item A formulation of topology-constrained crossover and extinction-driven repopulation in asynchronous evolutionary quantum circuit search.
  \item An empirical comparison of six topologies using final search fitness and best-so-far trajectories, with explicit reporting of unequal population sizes and run counts.
  \item A genealogy-based analysis of lineage propagation, complemented by accounting for rejected offspring and evaluations made stale by extinction.
\end{enumerate}


\section{Related Work}
\label{sec:related_work}

\noindent \textbf{Island models and migration topology.}
Island models maintain diversity and support parallel search by dividing a population into groups that evolve independently and periodically exchange individuals~\cite{Whitley2015The}. Da Silveira \etal showed that topology and migration policy affect solution quality and parallel speedup, and later studied how to reconfigure heterogeneous islands during a run~\cite{DaSilveira2023On,DaSilveira2024On}. Other studies compare information-sharing schemes~\cite{Abdi2023On}, propose alternatives to the ring, star, and mesh~\cite{Bielaszek2025-mh}, or evolve the topology itself~\cite{Wurth2024-fc}. Island models have also been extended with per-island surrogates and adaptive knowledge transfer~\cite{Zhang2025-vj} and evaluated in coevolutionary settings~\cite{Marcondes2026A}.

\noindent \textbf{Islands in neuroevolution.} Neuroevolution searches over network structures and weights~\cite{stanley2002evolving,liu2021survey}. EXAMM uses asynchronous islands to evolve recurrent networks for time-series forecasting~\cite{ororbia2019examm}. In EXAMM, repopulating the worst islands from the best ones improves search efficiency~\cite{thakur2023efficient}, and passing trained weights to offspring speeds up their training~\cite{lyu2021experimental}. This design has also been used in graph-based genetic programming~\cite{murphy2024exa} and quantum circuit search with EXAQC~\cite{kar2026investigating}. We use EXAMM's fully connected topology as the baseline for testing what happens when islands can draw parents only from their neighbors.

\noindent \textbf{Evolutionary quantum architecture search.} Circuit architecture affects trainability, including the risk of barren plateaus~\cite{mcclean2018barren,cerezo2021cost}, as well as expressibility and entangling capability~\cite{sim2019expressibility,hubregtsen2021evaluation}. Quantum architecture search has used supernets, hierarchical representations, and graph rewriting~\cite{du2022quantum,lourens2023hierarchical,ewen2025application}. Evolutionary methods have been used for circuit synthesis and optimization~\cite{lukac2003evolutionary,ruican2008genetic,sunkel2023ga4qco,sunkel2025quantum,kolle2025evaluating} and for variational circuit architecture search~\cite{ding2022evolutionary,ding2023multi,giovagnoli2023qneat,zhang2022evolutionary,zhang2023evolutionary,li2023eqnas,ma2024continuous,li2025aqea,chen2025evolutionary,rubio2025towards}. Most of these studies use a single population. Miranda \etal use islands to synthesize target unitaries without training the circuits or comparing topologies~\cite{miranda2021synthesis}.

\noindent \textbf{Scope of this study.}
We compare island topologies in EXAQC, where offspring train asynchronously and can inherit trained parameters. Islands exchange genetic material by drawing crossover parents from neighboring islands. The same connections also determine which islands can reseed an extinct island. We track how successful lineages spread and how often extinction makes evaluations stale. Our experiments measure the combined effect of the connections used for crossover and reseeding.

\section{Methodology}
\label{sec:methodology}

Circuit representations, operators, and training follow EXAQC~\cite{kar2026evolutionary}. Here we specify the island populations, topology-constrained parent selection, and asynchronous extinction/repopulation mechanisms.

\definecolor{islandfill}{HTML}{E8EEF6}
\definecolor{islandline}{HTML}{2F4A6D}
\definecolor{hubfill}{HTML}{2F4A6D}
\definecolor{hubline}{HTML}{1C2E45}
\definecolor{edgecolor}{HTML}{6B7785}
\definecolor{extracolor}{HTML}{B5562A}
\begin{figure}[!htb]
\centering
  \resizebox{0.85\linewidth}{!}{%
    \begin{minipage}{\linewidth}
  \centering
  \tikzset{
    isl/.style={circle, draw=islandline, fill=islandfill, line width=0.6pt,
      minimum size=5.2mm, inner sep=0pt, font=\scriptsize\sffamily},
    hub/.style={isl, draw=hubline, fill=hubfill, text=white},
    lnk/.style={draw=edgecolor, line width=0.55pt},
    dlnk/.style={lnk, -{Stealth[length=1.7mm, width=1.3mm]}, shorten >=0.4pt},
    xlnk/.style={dlnk, draw=extracolor, dashed, dash pattern=on 2pt off 1.2pt},
  }
  \newcommand{\ringnodes}[1][isl]{%
    \foreach \i in {0,...,8} {\node[#1] (n\i) at ({90-\i*40}:1.3) {\i};}}
  \newcommand{\panel}[2]{%
    \begin{subfigure}[b]{0.31\textwidth}
      \centering
      \begin{tikzpicture}
        \useasboundingbox (-1.75,-1.65) rectangle (1.75,1.65);
        #1
      \end{tikzpicture}
      \caption{#2}
    \end{subfigure}}

  \panel{%
    \ringnodes
    \begin{scope}[on background layer]
      \foreach \i in {0,...,7} {
        \pgfmathtruncatemacro{\s}{\i+1}
        \foreach \j in {\s,...,8} {\draw[lnk, draw=edgecolor!70] (n\i) -- (n\j);}
      }
    \end{scope}
  }{Fully connected}\hfill
  \panel{%
    \ringnodes
    \begin{scope}[on background layer]
      \foreach \i in {0,...,8} {
        \pgfmathtruncatemacro{\j}{mod(\i+1,9)}
        \draw[lnk] (n\i) -- (n\j);
      }
    \end{scope}
  }{Ring}\hfill
  \panel{%
    \node[hub] (n0) at (0,0) {0};
    \foreach \i in {1,...,8} {\node[isl] (n\i) at ({90-(\i-1)*45}:1.3) {\i};}
    \begin{scope}[on background layer]
      \foreach \i in {1,...,8} {\draw[lnk] (n0) -- (n\i);}
    \end{scope}
  }{Star (hub $I_0$)}

  \vspace{2mm}

  \panel{%
    \foreach \x in {0,1,2} {
      \foreach \y in {0,1,2} {
        \pgfmathtruncatemacro{\k}{3*\x+\y}
        \node[isl] (n\k) at ({(\y-1)*1.15},{(1-\x)*1.15}) {\k};
      }
    }
    \begin{scope}[on background layer]
      \foreach \x in {0,1,2} {
        \foreach \y in {0,1} {
          \pgfmathtruncatemacro{\a}{3*\x+\y}\pgfmathtruncatemacro{\b}{\a+1}
          \draw[lnk] (n\a) -- (n\b);
        }
      }
      \foreach \x in {0,1} {
        \foreach \y in {0,1,2} {
          \pgfmathtruncatemacro{\a}{3*\x+\y}\pgfmathtruncatemacro{\b}{\a+3}
          \draw[lnk] (n\a) -- (n\b);
        }
      }
    \end{scope}
  }{2-D mesh ($3 \times 3$)}\hfill
  \panel{%
    \node[hub] (n0) at (0,1.3) {0};
    \node[isl] (n1) at (-0.9,0.45) {1};
    \node[isl] (n2) at (0.9,0.45) {2};
    \node[isl] (n3) at (-1.35,-0.4) {3};
    \node[isl] (n4) at (-0.45,-0.4) {4};
    \node[isl] (n5) at (0.45,-0.4) {5};
    \node[isl] (n6) at (1.35,-0.4) {6};
    \node[isl] (n7) at (-1.8,-1.25) {7};
    \node[isl] (n8) at (-0.9,-1.25) {8};
    \begin{scope}[on background layer]
      \foreach \p/\c in {0/1,0/2,1/3,1/4,2/5,2/6,3/7,3/8} {\draw[lnk] (n\p) -- (n\c);}
    \end{scope}
  }{Binary tree (root $I_0$)}\hfill
  \panel{%
    \ringnodes
    \begin{scope}[on background layer]
      \foreach \i in {0,...,8} {
        \pgfmathtruncatemacro{\j}{mod(\i+1,9)}
        \draw[dlnk] (n\i) -- (n\j);
      }
      \foreach \a/\b in {0/5, 2/6, 4/8, 6/1, 8/3} {\draw[xlnk] (n\a) -- (n\b);}
    \end{scope}
  }{Random, directed (out-degree $1$--$2$)}
  \end{minipage}%
  }
  \caption{Topology examples for $K=9$. An edge $I_i\to I_j$ permits $I_i$ to draw parents from $I_j$ for crossover and reseeding. Panels (a)--(e) are undirected. In (f), solid arrows ensure reachability; dashed arrows are random additional edges.}
  \label{fig:topologies}
\end{figure}
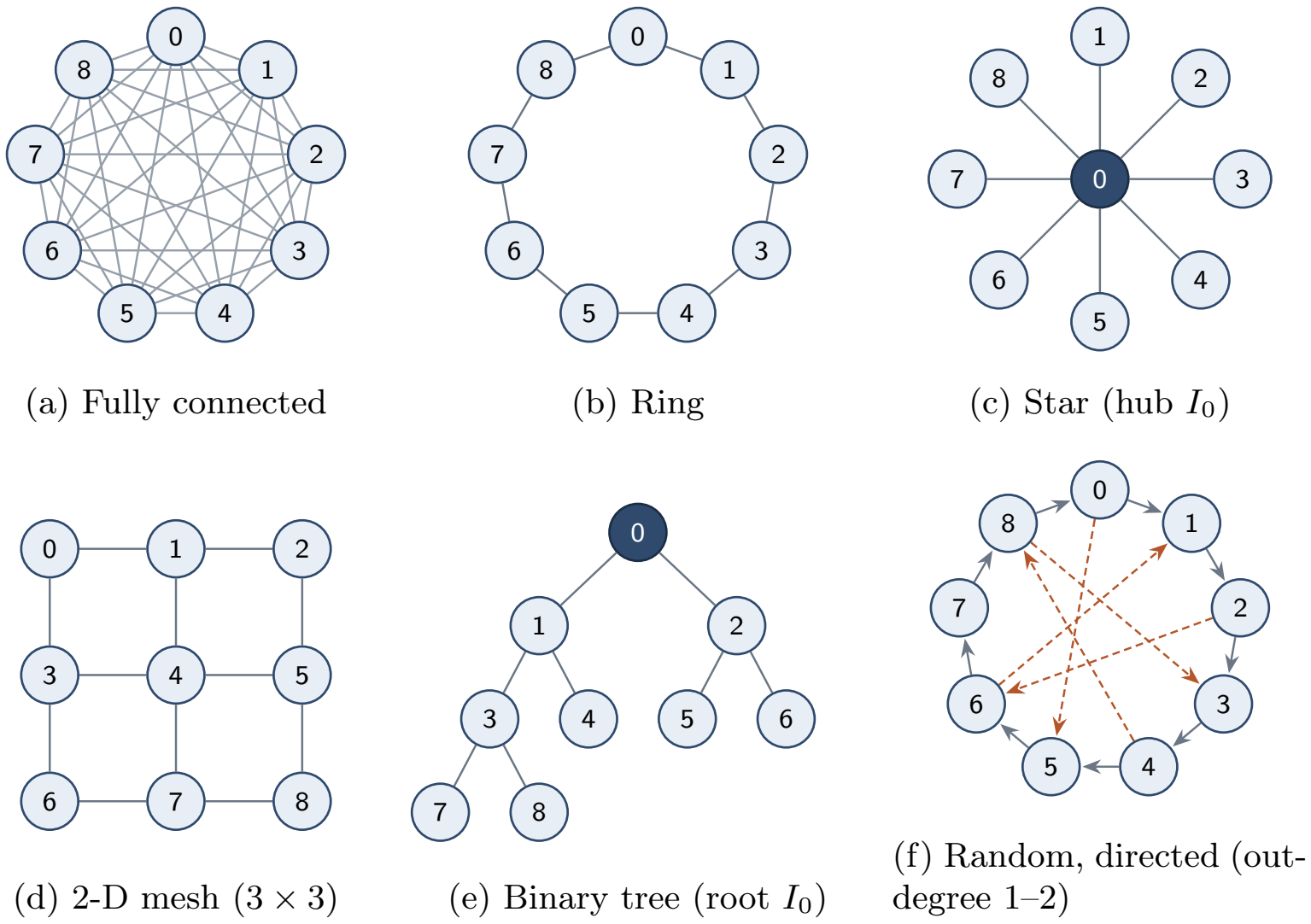

\subsection{Island Model}
\label{sec:method:islands}

The population is split into $K$ islands $I_0, \dots, I_{K-1}$, each a steady-state population $P_i$ of capacity $M$ kept sorted best first. Each island has a set of neighbors $\mathcal{N}(I_i)$ given by the connection topology (Section~\ref{sec:method:topologies}). There is no routine migration by copying stored genomes between islands. Genetic material moves only when a child is generated by crossover from parents on different islands is inserted into its target island, or when an extinct island is refilled from a neighbor. An island is \emph{initializing} until it first holds $M$ genomes, then \emph{full}, and \emph{repopulating} after an extinction event until it refills. Each child is inserted only into the island it was generated for. It is discarded if that island was repopulated after the child was generated (unless the child is a new global best), if the island already holds a better genome with the same enabled gates, or if it ranks below the island's $M$ best genomes.

\paragraph{Parent selection.}
Target islands are chosen round-robin. Until every island has filled, children are random mutations of the empty circuit and are placed on the emptiest island. After that, a child produced by mutation takes its parent from the target island $P_t$. A child produced by crossover is \emph{intra-island} with probability $p_{\mathrm{intra}}$, with all parents drawn from $P_t$. Otherwise it is \emph{inter-island}: the first parent comes from $P_t$ and the remaining parents are drawn from $\bigcup_{I_j \in \mathcal{N}(I_t)} P_j$. If the chosen mode has too few candidates, the other mode is used instead. While $I_t$ is repopulating, $P_t$ is replaced in all of the above by the population of its best neighbor,
\begin{equation}
  I^\ast(I_t) = \operatorname*{arg\,best}_{I_j \in \mathcal{N}(I_t),\; P_j \neq \emptyset} P_j[0].
  \label{eq:best-neighbor}
\end{equation}


\subsection{Connection Topologies}
\label{sec:method:topologies}

The topology fixes $\mathcal{N}(I_i)$ at the start of the run, and extinction does not modify it. We compare six topologies (Fig.~\ref{fig:topologies}) \cite{gordon2025environmental}: \emph{fully connected}, in which every island neighbors every other; \emph{ring}, $\mathcal{N}(I_i) = \{I_{i \pm 1 \bmod K}\}$; \emph{star}, in which a hub $I_0$ neighbors every island and each leaf neighbors only the hub; \emph{2-D mesh}, an $X \times Y$ grid ($XY = K$) with up, down, left and right neighbors and no wrap-around; \emph{tree}, an $m$-ary tree in which each parent and child are neighbors; and \emph{random}, a directed graph made by joining the islands in a directed ring and then adding random outgoing edges until each island's out-degree is uniform on $[e_{\min}, e_{\max}]$. Random is the only directed topology. An edge $I_i\to I_j$ denotes permission for $I_i$ to select parents from $I_j$; genetic information therefore flows from $I_j$ toward $I_i$. Its directed ring ensures that there is at least one path from any island to any other island. The random-graph seed and realized adjacency list are needed to reproduce a run. These topological graphs restricts crossover and reseeding (Eq.~\eqref{eq:best-neighbor}); islands select parents from neighbors and repopulate from a locally strong neighbor rather than the global best (as in a fully connected topology).

\subsection{Extinction and Repopulation}
\label{sec:method:extinction}

Algorithm~\ref{alg:extinction} gives the order of processing evaluated genomes and extinction. The master generates offspring on request from idle workers and processes evaluated (trained) genomes asynchronously, counting all evaluations toward the budget $G$, including rejected children.  After every $G_{\mathrm{ext}}$ evaluated genomes, including rejected children, up to $k$ eligible full islands with the worst best genome are cleared. Eligibility is deterimined using the global genome-number gap $\nu-\nu_i>G_{\mathrm{next}}$, where $\nu_i$ is the island's last extinction marker. A cleared island records the current global genome number and enters repopulation. A returned evaluated child generated before that marker is stale unless it establishes a new global best. The comparator $\prec$ below means better task fitness, accounting for whether the task minimizes loss (classification) or maximizes reward (reinforcement learning).

\begin{algorithm}[t]
\caption{Processing an evaluated child and triggering island extinction}
\label{alg:extinction}
\small
\begin{algorithmic}[1]
\REQUIRE Trained child $c$ targeting $I_t$, child number $\nu_c$; current global genome number $\nu$; processed-return count $n$
\STATE \textbf{if} $c\prec g_{\mathrm{best}}$ \textbf{then} $g_{\mathrm{best}}\gets c$
\IF{$\nu_c<\nu_t$ \AND $c\ne g_{\mathrm{best}}$}
  \STATE Discard $c$ as stale
\ELSIF{$\exists h\in P_t$ with the same enabled gates as $c$}
  \STATE Keep the better of $c$ and $h$
\ELSE
  \STATE Insert $c$ into $P_t$
  \STATE \textbf{if} $|P_t|>M$ \textbf{then} remove the worst genome
\ENDIF
\STATE $n\gets n+1$
\IF{$n\bmod G_{\mathrm{ext}}=0$}
  \STATE $E\gets\{I_i: I_i\text{ full},\ \nu-\nu_i>G_{\mathrm{next}}\}$
  \FOR{each of the $\min(k,|E|)$ worst islands $I_i\in E$}
    \STATE $P_i\gets\emptyset$; $\nu_i\gets\nu$; mark $I_i$ repopulating
  \ENDFOR
\ENDIF
\end{algorithmic}
\end{algorithm}


\section{Experimental Design}
\label{sec:design}
We ask: \textbf{RQ1}, does connectivity change the best fitness found within the available budget? \textbf{RQ2}, how does it change lineage propagation and the fraction of rejected or stale evaluations? Protocols are shared across topologies within a setting, subject to the population and replication differences below. Table~\ref{tab:exp:fixed} summarizes all hyperparameter configurations.

\subsection{Tasks and Configurations}
\label{sec:exp:tasks}
\paragraph{Classification.}
Iris, Seeds, Wine, and Breast Cancer contain 150, 210, 178, and 569 samples, with 4, 7, 13, and 30 features. Their input/output qubit counts are 4/2, 7/2, 13/2, and 8/1. The first three use identity encoder and linear decoder layers (from classical into quantum and vice versa); Breast Cancer uses a linear encoder and clipped decoder layer. Angle Encoding was used for all the datasets to assign values to the initial $RY$ gates using the output of the encoders. Each run used a 80/10/10 training/validation/test split. Fitness averages the train and validation losses, so both splits participate in search; reported accuracy is on held-out test performance. All six topologies have ten runs per dataset. Islands have capacity 10, with six islands. Random out-degree is in $[1,2]$.


\begin{figure}[!htb]
    \centering
    \includegraphics[scale=0.3]{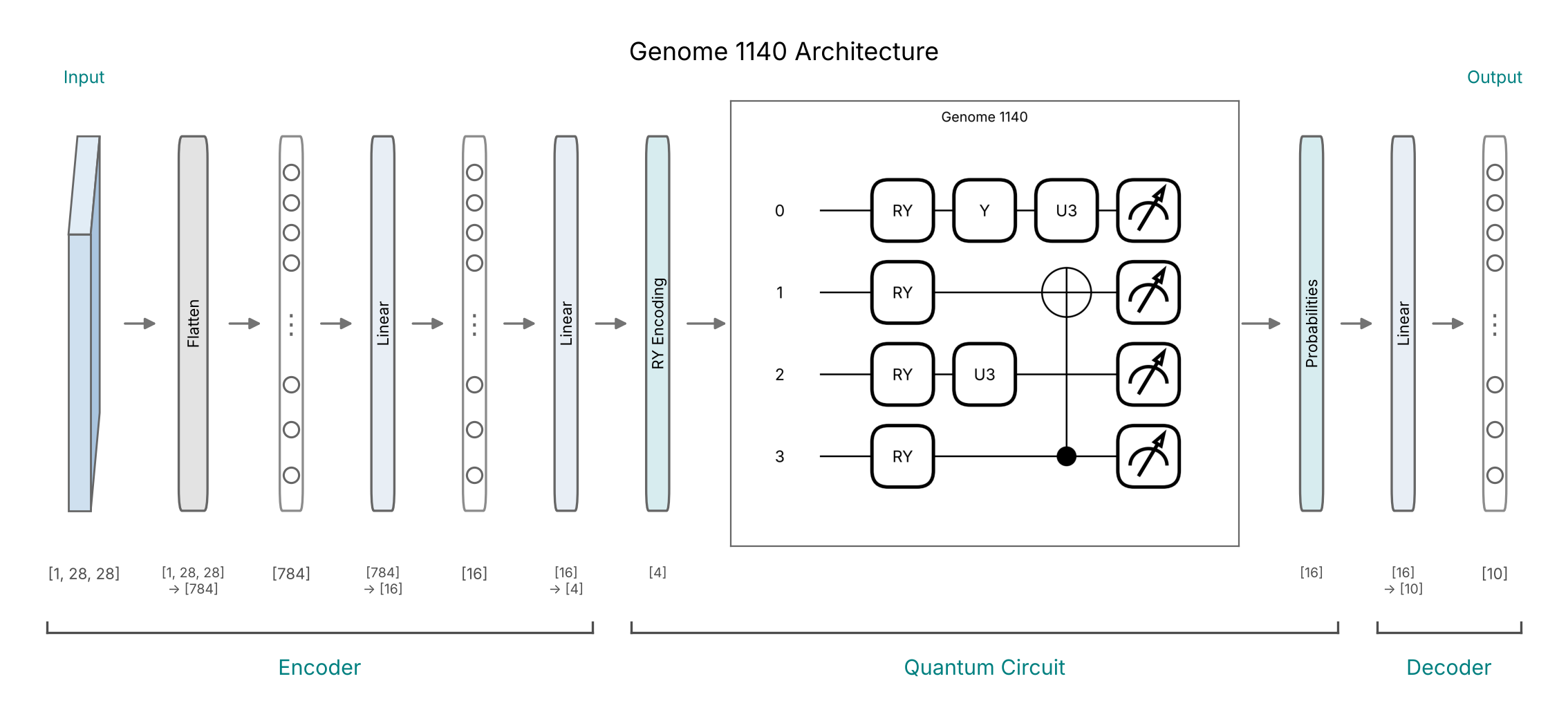}
    \caption{Best MNIST genome found (genome 1140, fully connected topology, seed 4), drawn by EXAQC. A classical encoder maps the image to four RY angles. Evolution kept four gates: a Pauli-$Y$, two $U3$ rotations and a CNOT. The decoder maps the 16 output probabilities to ten classes.}
    \label{fig:example-genome}
\end{figure}

\noindent\textit{Image classification.} MNIST and Fashion-MNIST each contain 60{,}000 training images of $28\times28$ grayscale pixels in ten classes. Pixel values are min--max normalized, and each run holds out 10\% of the training images for validation and is then evaluated on the test images. The small classical encoder flattens the image to 784 values, passes them through a hidden layer of 16 units with ReLU, and then through a layer of four units with tanh output. These four values set the angles of RY gates on the four input qubits. The circuit reads out the probabilities of the 16 basis states of four output qubits, and a linear layer maps them to the ten classes. Figure~\ref{fig:example-genome} shows the best MNIST genome found. Each child is trained with Adam for up to 20 epochs with batch size 64, and training stops early after three epochs without improvement. All six topologies use six islands of capacity 10: fully connected, ring, star, a $2\times3$ mesh, a binary tree, and random out-degree in $[1,3]$.

\paragraph{RL suite.} 
We use Acrobot, CartPole, slippery $4\times4$ FrozenLake, MountainCarContinuous, and Walker2d~\cite{towers2026gymnasium,todorov2012mujoco}. A linear encoder feeds RY gates, and a linear decoder maps output-qubit Pauli-$Z$ expectations to policy outputs. Input/output qubit counts are 4/4, 4/3, 4/5, 2/3, and 6/7, respectively. Each child is trained with PPO~\cite{schulman2017proximal} for 200 episodes, then evaluated for 10 episodes. Fitness is $0.9\bar R_{\mathrm{eval}}+0.1\bar R_{\mathrm{train}}$. The pooled suite spans 5 benchmarks: Acrobot, CartPole, FrozenLake, MountainCarContinuous, and Walker2d. Coverage and replication vary by topology (Table~\ref{tab:res:rl}). The stated population is ten islands of ten, with a $2\times5$ mesh and random out-degree in $[1,3]$. Per-child simplex hyperparameter optimization~\cite{kini2023co} uses common initial ranges. Topology can therefore affect inherited hyperparameter trajectories as well as circuit ancestry.

\subsection{Shared Protocol and Measures}
\label{sec:exp:fixed}
Table~\ref{tab:exp:fixed} summarizes the shared protocol. Extinction is enabled in every reported configuration, so topology controls both crossover and repopulation. All classification and reinforcement runs use fixed hyperparameters. 

\begin{table}[!htb]
\centering
\caption{Search settings for the reinforcement and classification runs. 
}

\label{tab:exp:fixed}
\footnotesize
\setlength{\tabcolsep}{4pt}
\begin{tabular}{@{}llll@{}}
\toprule
Setting & UCI & Image & RL suite \\
\midrule
Islands $K\times M$ & $6\times10$ & $6\times10$ & $10\times10$ \\
Evaluation budget & 2000 & 1142 & 10,000 \\
Workers & 15 & 143 & 143 \\
$G_{\mathrm{ext}}/G_{\mathrm{next}}/k$ & 100 / 200 / 1 & 100 / 200 / 1 & 100 / 200 / 1 \\
$p_{\mathrm{intra}}$ & 0.5 & 0.5 & 0.5 \\
Crossover (bin./$n$-ary/exp.) & 0.1 / 0.1 / 0.1 & 0 / 0.2 / 0.1 & $[0.05,0.15]$ each \\
Mutations per child & 1--5 & 1--5 & 1--3 \\
$n$-ary parent count & 2--5 & 2--5 & 2--7 \\
Optimizer & Adam & Adam & PPO + Adam \\
Learning rate & 0.005 & 0.001 & $10^{-4}$ \\
Training length & $\le 30$ epochs & $\le 50$ epochs & $\le 200$ episodes \\
Batch / rollout & 3 & 64 & 512--2048 steps \\
Early stopping & 3 epochs & 3 epochs & 30 updates \\
\bottomrule
\end{tabular}
\end{table}

RQ1 is measured by the best fitness at the end of the run and by the area under the best-so-far curve. RQ2 is measured by four quantities. The \emph{inter-island share} is the fraction of crossover children whose parents come from different islands. The \emph{takeover time} is the number of insertions until descendants of a new global best are held on at least half of the islands at once. The \emph{reached share} is the fraction of global bests whose descendants ever reach that threshold. The \emph{rejection shares} are the fractions of children, and of training time, discarded for each reason (stale, worse than the island, or duplicate). Within each run, takeover time is the median over all of its global bests; all measures are then reported as mean $\pm$ standard deviation over runs.


\subsection{Statistical Analysis}
\label{sec:exp:stats}

All tests are non-parametric, as we have few (10) runs per configuration. A Kruskal--Wallis test checks whether any topology differs from the others. If one does, pairs are compared with two-sided Mann--Whitney $U$ tests with Holm correction. Two topologies alone are compared with an exact Mann--Whitney $U$ test. A Friedman test checks whether the topologies keep the same ranking across datasets or environments. The effect size $\hat{A}_{12}$ is the probability that a run of one topology beats a run of the other (0.5 means no difference). We use $\alpha = 0.05$.

\section{Results and Discussion}
\label{sec:results}

\subsection{Search Quality (RQ1)}
\label{sec:res:quality}

\paragraph{UCI classification.}
Across the four UCI datasets, the Kruskal--Wallis tests did not detect differences in final loss among the six topologies (Table~\ref{tab:res:best}, all $p \geq 0.11$). The topology with the lowest mean loss varied by dataset: fully connected on Seeds and Wine, ring on Iris, and random on Breast Cancer. Wine showed the largest gap: the fully connected topology had a mean loss of $0.015$, compared with about $0.044$ for both mesh and tree. The overall test for Wine gave $p=0.11$, so this difference remains uncertain.

\begin{table}[t]
  \centering
  \caption{Classification: best fitness (loss $\times 10^{2}$, lower is better) with mean $\pm$ standard deviation over runs. Steady state is a single population of 30 with the same budget and training settings, shown as a reference.}
  \label{tab:res:best}
  \footnotesize
  \setlength{\tabcolsep}{3.6pt}
  \resizebox{\textwidth}{!}{%
  \begin{tabular}{@{}llccccccc@{}}
  \toprule
    & Iris & Seeds & Wine & Br. Cancer & MNIST & Fashion-MNIST \\
    \midrule
    Loss & $3.3 \pm 0.41$ & $5.45 \pm 2.7$ & $2.41 \pm 2.33$ & $3.47 \pm 1.5$ & $1.83 \pm 0.02$ & $8.26 \pm 0.35$ \\
    Acc. (\%) & $99.03 \pm 0.24$ & $98.51 \pm 1.2$ & $100.00 \pm 0.00$ & $98.44 \pm 0.30$ & $96.83 \pm 1.02$ & $87.74 \pm 0.88$ \\
   \bottomrule
  \end{tabular}}
\end{table}

\begin{table}[!htb]
  \centering
  \caption{Classification: best fitness (loss $\times 10^{2}$, lower is better)on test split, mean $\pm$ standard deviation over 10 runs. The best mean per dataset is in bold. $p$: Kruskal--Wallis test across the six topologies.}
  \label{tab:res:best}
  \footnotesize
  \setlength{\tabcolsep}{3.6pt}
  \resizebox{\textwidth}{!}{%
  \begin{tabular}{@{}llccccccc@{}}
    \toprule
    Dataset & & Fully conn. & Ring & Star & 2-D mesh & Tree & Random & $p$ \\
    \midrule
    Iris & loss & $3.65 \pm 1.27$ & $\mathbf{3.33 \pm 0.45}$ & $3.58 \pm 1.18$ & $3.65 \pm 1.19$ & $3.63 \pm 0.98$ & $3.47 \pm 1.14$ & 0.98 \\
         & acc.\ (\%) & $98.50 \pm 0.56$ & $98.67 \pm 0.75$ & $98.58 \pm 0.63$ & $98.83 \pm 0.80$ & $98.75 \pm 0.51$ & $\mathbf{98.84 \pm 0.54}$ & 0.72 \\
    Seeds & loss & $\mathbf{5.02 \pm 1.41}$ & $5.83 \pm 1.17$ & $7.37 \pm 2.05$ & $6.45 \pm 2.62$ & $7.43 \pm 1.53$ & $6.07 \pm 2.01$ & 0.28 \\
          & acc.\ (\%) & $\mathbf{98.69 \pm 0.62}$ & $97.80 \pm 0.62$ & $97.08 \pm 0.90$ & $97.74 \pm 1.64$ & $97.86 \pm 0.85$ & $97.92 \pm 1.13$ & 0.23 \\
    Wine & loss & $\mathbf{1.51 \pm 1.00}$ & $2.60 \pm 1.58$ & $2.28 \pm 1.14$ & $4.42 \pm 1.89$ & $4.44 \pm 2.32$ & $2.30 \pm 1.47$ & 0.11 \\
         & acc.\ (\%) & $99.32 \pm 0.70$ & $99.23 \pm 0.76$ & $\mathbf{99.84 \pm 0.36}$ & $98.51 \pm 1.24$ & $98.66 \pm 1.38$ & $99.69 \pm 0.70$ & 0.15 \\
    Br.\ Cancer & loss & $3.48 \pm 0.40$ & $3.47 \pm 0.20$ & $3.51 \pm 0.26$ & $3.47 \pm 0.18$ & $3.49 \pm 0.17$ & $\mathbf{3.46 \pm 0.28}$ & 0.70 \\
                & acc.\ (\%) & $\mathbf{98.86 \pm 0.51}$ & $98.60 \pm 0.59$ & $98.70 \pm 0.39$ & $98.72 \pm 0.14$ & $98.61 \pm 0.54$ & $98.62 \pm 0.22$ & 0.89 \\
    \midrule
    MNIST & loss & $19.11 \pm 1.52$ & $19.15 \pm 1.38$ & $19.49 \pm 0.71$ & $19.22 \pm 1.05$ & $\mathbf{19.01 \pm 1.41}$ & $19.85 \pm 0.85$ & 0.86 \\
          & acc.\ (\%) & $95.08 \pm 0.36$ & $95.16 \pm 0.24$ & $95.18 \pm 0.33$ & $\mathbf{95.30 \pm 0.33}$ & $95.24 \pm 0.19$ & $94.88 \pm 0.34$ & 0.47 \\
    Fashion-MNIST & loss & $36.00 \pm 0.70$ & $36.48 \pm 0.71$ & $\mathbf{35.58 \pm 0.43}$ & $35.86 \pm 0.76$ & $35.75 \pm 0.49$ & $36.25 \pm 1.05$ & 0.42 \\
                  & acc.\ (\%) & $88.03 \pm 0.22$ & $87.84 \pm 0.45$ & $\mathbf{88.05 \pm 0.26}$ & $87.98 \pm 0.39$ & $87.96 \pm 0.43$ & $87.97 \pm 0.38$ & 0.99 \\
    \bottomrule
  \end{tabular}}
\end{table}

Figure~\ref{fig:convergence} shows how the best loss found so far changed as more genomes were evaluated. The curves stayed close together on Iris and Breast Cancer, while the fully connected topology pulled ahead on Seeds and Wine. On Wine, its mean best loss was still falling near the end of the 2{,}000-genome budget. The final values therefore describe what each topology found within the allotted evaluations.


\definecolor{tFC}{HTML}{000000}
\definecolor{tRing}{HTML}{E69F00}
\definecolor{tStar}{HTML}{56B4E9}
\definecolor{tMesh}{HTML}{009E73}
\definecolor{tTree}{HTML}{D55E00}
\definecolor{tRand}{HTML}{CC79A7}
\pgfplotstableread{
x    fc      ring    star    mesh    tree    rand
100  0.17512 0.22013 0.21407 0.26188 0.21846 0.20173
200  0.11087 0.10578 0.11649 0.14256 0.11306 0.12729
300  0.09579 0.08962 0.08181 0.09461 0.08283 0.08850
400  0.07406 0.07282 0.06870 0.07568 0.07367 0.07820
500  0.06957 0.06588 0.05955 0.06411 0.05995 0.06324
600  0.05974 0.05996 0.05319 0.05823 0.05496 0.05778
700  0.05360 0.05109 0.04914 0.05300 0.04659 0.05440
800  0.05031 0.04814 0.04552 0.04846 0.04452 0.05058
900  0.04792 0.04668 0.04265 0.04588 0.04322 0.04942
1000 0.04533 0.04486 0.04106 0.04390 0.04148 0.04464
1100 0.04302 0.04353 0.04015 0.04106 0.04107 0.04279
1200 0.04168 0.04244 0.03981 0.04099 0.04088 0.04167
1300 0.03888 0.03881 0.03927 0.04043 0.04068 0.03953
1400 0.03801 0.03836 0.03836 0.04008 0.04045 0.03849
1500 0.03767 0.03724 0.03791 0.03944 0.03948 0.03560
1600 0.03742 0.03588 0.03770 0.03819 0.03876 0.03560
1700 0.03726 0.03556 0.03722 0.03792 0.03852 0.03542
1800 0.03680 0.03528 0.03588 0.03792 0.03817 0.03542
1900 0.03674 0.03526 0.03582 0.03769 0.03713 0.03539
2000 0.03646 0.03326 0.03582 0.03654 0.03631 0.03472
}\curveIris
\pgfplotstableread{
x    fc      ring    star    mesh    tree    rand
100  0.25992 0.26896 0.26025 0.27241 0.25440 0.24207
200  0.21323 0.23267 0.20937 0.23184 0.21721 0.20354
300  0.19199 0.19792 0.19088 0.18750 0.19700 0.17910
400  0.17561 0.17328 0.17300 0.17547 0.17599 0.16369
500  0.15266 0.15587 0.15943 0.15343 0.16018 0.15298
600  0.13153 0.14106 0.14884 0.14261 0.15180 0.13519
700  0.12295 0.12165 0.14036 0.12988 0.14227 0.12023
800  0.11721 0.11262 0.13266 0.11515 0.13184 0.11792
900  0.10644 0.10550 0.13055 0.11026 0.12508 0.11212
1000 0.09632 0.10440 0.12422 0.10650 0.11641 0.10648
1100 0.08960 0.09890 0.11945 0.09911 0.11240 0.09882
1200 0.07888 0.09050 0.11138 0.09662 0.10689 0.09871
1300 0.07184 0.08265 0.10923 0.09166 0.10172 0.09377
1400 0.06604 0.08030 0.10530 0.08809 0.09505 0.08960
1500 0.06368 0.07695 0.10320 0.08324 0.09054 0.08157
1600 0.06093 0.07206 0.09695 0.07962 0.08826 0.07577
1700 0.05526 0.06828 0.09319 0.07409 0.08293 0.07354
1800 0.05321 0.06399 0.08771 0.07372 0.07787 0.06824
1900 0.05267 0.05901 0.08194 0.06897 0.07773 0.06629
2000 0.05041 0.05828 0.07372 0.06455 0.07425 0.06067
}\curveSeeds
\pgfplotstableread{
x    fc      ring    star    mesh    tree    rand
100  0.38270 0.36600 0.40024 0.40464 0.34177 0.36753
200  0.25288 0.25668 0.30959 0.30179 0.25605 0.23792
300  0.18772 0.20376 0.24383 0.21027 0.20610 0.19246
400  0.16459 0.16862 0.19625 0.17365 0.18765 0.15750
500  0.13610 0.13143 0.15209 0.16840 0.15415 0.13617
600  0.10411 0.12202 0.14330 0.14065 0.13679 0.12319
700  0.08434 0.11035 0.11785 0.12730 0.13245 0.10238
800  0.07425 0.09849 0.10107 0.11389 0.11754 0.09685
900  0.06011 0.09643 0.08209 0.10833 0.10690 0.08756
1000 0.05225 0.07222 0.06824 0.09887 0.10010 0.08141
1100 0.04173 0.06141 0.05800 0.09664 0.08606 0.07339
1200 0.03773 0.05084 0.05559 0.09090 0.07875 0.06768
1300 0.03470 0.04659 0.04733 0.08705 0.07602 0.06218
1400 0.03261 0.04394 0.04349 0.07496 0.07297 0.05481
1500 0.02980 0.03926 0.03791 0.06908 0.06810 0.04713
1600 0.02672 0.03760 0.03435 0.06229 0.06648 0.03948
1700 0.02155 0.03169 0.03087 0.06011 0.06195 0.03650
1800 0.02151 0.02821 0.02746 0.05558 0.04957 0.03368
1900 0.02080 0.02687 0.02611 0.05182 0.04757 0.02619
2000 0.01645 0.02607 0.02316 0.04466 0.04438 0.02304
}\curveWine
\pgfplotstableread{
x    fc      ring    star    mesh    tree    rand
100  0.37652 0.37915 0.37823 0.37842 0.37981 0.37932
200  0.37437 0.37274 0.37179 0.37475 0.37191 0.37093
300  0.36750 0.36841 0.36590 0.36869 0.36689 0.36648
400  0.36396 0.36339 0.36168 0.36525 0.36294 0.36428
500  0.36095 0.35940 0.36000 0.36210 0.36086 0.36045
600  0.35898 0.35733 0.35822 0.36076 0.35791 0.35858
700  0.35728 0.35506 0.35629 0.35781 0.35700 0.35700
800  0.35538 0.35399 0.35519 0.35637 0.35439 0.35600
900  0.35439 0.35276 0.35406 0.35525 0.35439 0.35459
1000 0.35434 0.35111 0.35237 0.35512 0.35360 0.35367
1100 0.35278 0.35017 0.35196 0.35360 0.35310 0.35288
1200 0.35206 0.35005 0.35142 0.35317 0.35065 0.35208
1300 0.35096 0.34966 0.35025 0.35180 0.35065 0.35176
1400 0.35058 0.34858 0.35004 0.35091 0.35033 0.35041
1500 0.35019 0.34856 0.34956 0.35038 0.34963 0.34948
1600 0.34933 0.34782 0.34937 0.34955 0.34888 0.34819
1700 0.34865 0.34760 0.34902 0.34820 0.34837 0.34782
1800 0.34865 0.34707 0.34882 0.34774 0.34785 0.34729
1900 0.34789 0.34691 0.34802 0.34755 0.34779 0.34692
2000 0.34789 0.34691 0.34731 0.34723 0.34750 0.34669
}\curveBC
\pgfplotstableread{
x    fc      ring    star    mesh    tree    rand
50 0.3723 0.3738 0.3659 0.3600 0.3692 0.4031
100 0.3549 0.3581 0.3456 0.3369 0.3248 0.3651
150 0.3273 0.3262 0.3325 0.3353 0.3108 0.3345
200 0.3002 0.2951 0.3076 0.3222 0.2965 0.2924
250 0.2722 0.2751 0.2543 0.2607 0.2466 0.2662
300 0.2589 0.2589 0.2386 0.2470 0.2460 0.2583
350 0.2503 0.2432 0.2348 0.2383 0.2421 0.2498
400 0.2410 0.2290 0.2343 0.2362 0.2312 0.2389
450 0.2317 0.2250 0.2299 0.2242 0.2286 0.2318
500 0.2221 0.2208 0.2219 0.2180 0.2231 0.2293
550 0.2181 0.2169 0.2189 0.2128 0.2154 0.2228
600 0.2110 0.2159 0.2146 0.2111 0.2107 0.2191
650 0.2080 0.2115 0.2146 0.2094 0.2099 0.2157
700 0.2074 0.2072 0.2088 0.2062 0.2061 0.2152
750 0.2066 0.2035 0.2078 0.2038 0.2032 0.2126
800 0.2037 0.2025 0.2060 0.2019 0.1975 0.2088
850 0.2018 0.2021 0.2030 0.2005 0.1971 0.2058
900 0.1998 0.1964 0.2003 0.1976 0.1952 0.2046
950 0.1974 0.1956 0.2001 0.1974 0.1939 0.2022
1000 0.1956 0.1944 0.1977 0.1946 0.1919 0.2004
1050 0.1936 0.1926 0.1968 0.1931 0.1919 0.1993
1100 0.1936 0.1923 0.1949 0.1930 0.1908 0.1993
1142 0.1911 0.1915 0.1949 0.1922 0.1901 0.1985
}\curveMNIST
\pgfplotstableread{
x    fc      ring    star    mesh    tree    rand
50 0.5245 0.5097 0.5219 0.5018 0.5196 0.5270
100 0.4843 0.4933 0.4958 0.4873 0.4871 0.4992
150 0.4667 0.4709 0.4866 0.4684 0.4640 0.4720
200 0.4544 0.4448 0.4585 0.4340 0.4441 0.4511
250 0.4195 0.4194 0.4126 0.4182 0.4177 0.4147
300 0.4002 0.4105 0.4041 0.4045 0.4086 0.4085
350 0.4002 0.4045 0.4032 0.3954 0.4048 0.4070
400 0.3945 0.3957 0.4015 0.3908 0.3927 0.3986
450 0.3856 0.3906 0.3939 0.3847 0.3906 0.3924
500 0.3840 0.3873 0.3798 0.3794 0.3837 0.3856
550 0.3779 0.3841 0.3796 0.3767 0.3782 0.3824
600 0.3736 0.3805 0.3762 0.3746 0.3747 0.3786
650 0.3736 0.3802 0.3741 0.3729 0.3735 0.3757
700 0.3715 0.3771 0.3692 0.3693 0.3718 0.3726
750 0.3698 0.3751 0.3638 0.3679 0.3684 0.3705
800 0.3651 0.3737 0.3630 0.3643 0.3663 0.3692
850 0.3633 0.3731 0.3610 0.3639 0.3646 0.3691
900 0.3630 0.3706 0.3608 0.3630 0.3621 0.3682
950 0.3616 0.3675 0.3576 0.3624 0.3616 0.3651
1000 0.3613 0.3662 0.3574 0.3623 0.3595 0.3641
1050 0.3604 0.3656 0.3573 0.3597 0.3578 0.3634
1100 0.3600 0.3653 0.3561 0.3597 0.3575 0.3625
1142 0.3600 0.3648 0.3558 0.3586 0.3575 0.3625
}\curveFashion
\newcommand{\topocurves}[1]{%
  \addplot[tFC,   thick]                 table[x=x,y=fc]{#1};
  \addplot[tRing, thick, dashed]         table[x=x,y=ring]{#1};
  \addplot[tStar, thick, dotted]         table[x=x,y=star]{#1};
  \addplot[tMesh, thick, dashdotted]     table[x=x,y=mesh]{#1};
  \addplot[tTree, thick, densely dashed] table[x=x,y=tree]{#1};
  \addplot[tRand, thick, loosely dashed] table[x=x,y=rand]{#1};}
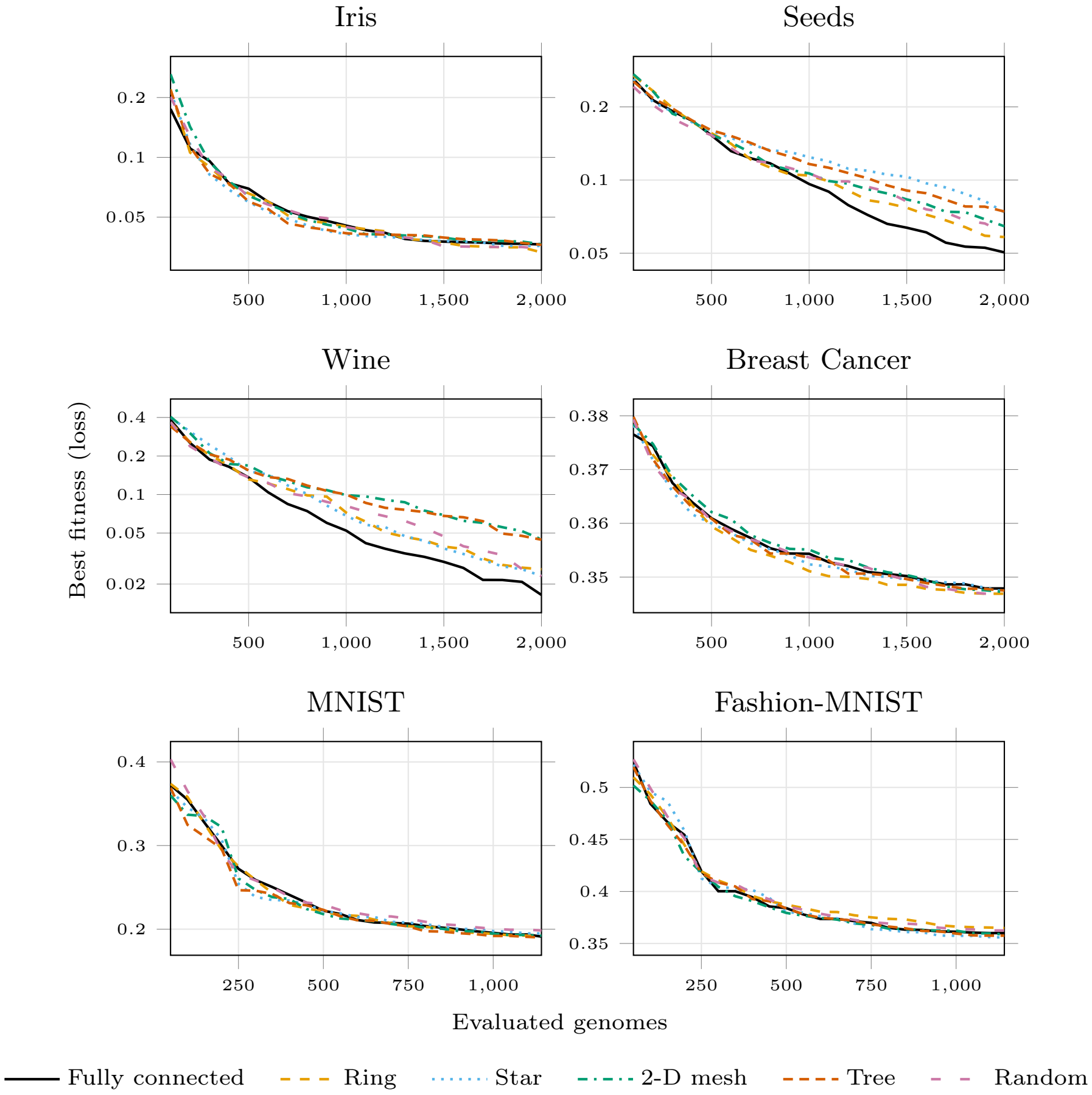
\begin{figure*}[!ht]
  \centering
  \begin{tikzpicture}
    \begin{groupplot}[
        group style={group size=2 by 3, horizontal sep=10mm, vertical sep=14mm},
        width=0.46\textwidth, height=0.32\textwidth,
        xmin=100, xmax=2000, xtick={500,1000,1500,2000},
        ticklabel style={font=\tiny}, title style={font=\footnotesize},
        grid=major, grid style={gray!20}, tick align=outside,
        scaled y ticks=false,
        yticklabel style={/pgf/number format/fixed, /pgf/number format/precision=3},
      ]
      \nextgroupplot[title=Iris, ymode=log, log ticks with fixed point, ytick={0.02,0.05,0.1,0.2,0.4}, legend to name=topolegend,
        legend columns=6, legend style={font=\scriptsize, draw=none,
        /tikz/every even column/.append style={column sep=3mm}}]
        \topocurves{\curveIris}
        \legend{Fully connected, Ring, Star, 2-D mesh, Tree, Random}
      \nextgroupplot[title=Seeds, ymode=log, log ticks with fixed point, ytick={0.02,0.05,0.1,0.2,0.4}]
        \topocurves{\curveSeeds}
      \nextgroupplot[title=Wine, ymode=log, log ticks with fixed point, ytick={0.02,0.05,0.1,0.2,0.4}]
        \topocurves{\curveWine}
      \nextgroupplot[title=Breast Cancer]
        \topocurves{\curveBC}
      \nextgroupplot[title=MNIST, xmin=50, xmax=1142, xtick={250,500,750,1000}]
        \topocurves{\curveMNIST}
      \nextgroupplot[title=Fashion-MNIST, xmin=50, xmax=1142, xtick={250,500,750,1000}]
        \topocurves{\curveFashion}
    \end{groupplot}
    \path (group c1r3.outer south) -- (group c2r3.outer south)
      node[midway, below, font=\scriptsize] {Evaluated genomes};
    \path (group c1r1.outer west) -- (group c1r3.outer west)
      node[midway, above, rotate=90, font=\scriptsize] {Best fitness (loss)};
  \end{tikzpicture}

  \vspace{1mm}
  \pgfplotslegendfromname{topolegend}
  \caption{Fitness Convergence for all classification benchmarks averaged over 10 runs per topology.}
  \label{fig:convergence}
\end{figure*}

\paragraph{Image classification.} On MNIST, mean best loss ranges from $19.01 \pm 1.41$ for the tree to $19.85 \pm 0.85$ for random (Kruskal--Wallis, $p = 0.86$), and mean accuracy from $94.88 \pm 0.34\%$ (random) to $95.30 \pm 0.33\%$ (mesh; $p = 0.47$). On Fashion-MNIST, star has the lowest mean loss ($35.58 \pm 0.43$) and ring the highest ($36.48 \pm 0.71$; $p = 0.42$), and the six accuracy means lie within $0.21$ percentage points of each other ($87.84$ to $88.05\%$; $p = 0.99$). The topologies with the lowest loss on the image datasets (tree and star) differ from those on Seeds and Wine (fully connected), which again argues against a single ordering. The best-so-far curves in Fig.~\ref{fig:convergence} almost overlap for all six topologies on both datasets. Most of the improvement happens in the first 500 genomes: mean best loss falls from about $0.37$ to $0.22$ on MNIST and from $0.52$ to $0.38$ on Fashion-MNIST, then improves only slowly to the end of the budget. These runs use six islands for every topology.

\paragraph{Reinforcement learning.}
Reported final-fitness tests detect no topology difference (Table~\ref{tab:res:rl}). Acrobot means differ by less than one return unit. CartPole reaches the evaluation ceiling, along with FrozenLake's weighted fitness which also reaches 1.0. MountainCarContinuous has large between-run variation: ring reaches $60.3\pm48.1$, whereas fully connected and tree remain near zero. 

\begin{table}[!ht]
  \centering
  \caption{RL suite results, mean $\pm$ standard deviation over runs. \textit{Best}: fitness of the best genome. \textit{Takeover}: number of insertions until descendants of a new global best are held on at least half of the islands. \textit{Reached}: percentage of global bests whose descendants ever reach half of the islands. \textit{Stale time}: percentage of total training time spent on children whose target island went extinct while they were being trained; these children are discarded, so this training is wasted. $p$: Kruskal--Wallis test across the topologies.}
  \label{tab:res:rl}
  \scriptsize
  \setlength{\tabcolsep}{2.5pt}
  \resizebox{\textwidth}{!}{%
  \begin{tabular}{@{}llrrrr@{}}
    \toprule
Environment & Topology & Best & Takeover & Reached & Stale time \\
    \midrule
Acrobot & Fully conn. & $-73.3 \pm 1.7$ & $\mathbf{625 \pm 146}$ & $\mathbf{72.9 \pm 9.4}$ & $24.0 \pm 2.4$ \\
 & Ring & $\mathbf{-72.9 \pm 1.1}$ & $1434 \pm 498$ & $47.0 \pm 12.9$ & $24.4 \pm 2.9$ \\
 & Star & $-73.5 \pm 0.7$ & $1062 \pm 158$ & $51.6 \pm 18.8$ & $21.3 \pm 1.7$ \\
 & 2-D mesh & $-73.7 \pm 1.6$ & $1022 \pm 183$ & $54.3 \pm 11.6$ & $22.2 \pm 2.6$ \\
 & Tree & $-73.3 \pm 1.3$ & $2001 \pm 1010$ & $32.5 \pm 18.9$ & $23.5 \pm 1.3$ \\
 & Random & $-73.2 \pm 1.8$ & $1440 \pm 824$ & $49.5 \pm 8.1$ & $23.9 \pm 3.7$ \\
 & $p$ & 0.88 & 0.008 & 0.017 & 0.21 \\
    \midrule
CartPole & Fully conn. & $500 \pm 0$ & $\mathbf{729 \pm 222}$ & $\mathbf{61.8 \pm 9.5}$ & $18.0 \pm 0.7$ \\
 & Ring & $500 \pm 0$ & $1347 \pm 221$ & $36.6 \pm 11.1$ & $17.7 \pm 2.1$ \\
 & Star & $500 \pm 0$ & $815 \pm 184$ & $54.6 \pm 14.7$ & $17.7 \pm 1.4$ \\
 & 2-D mesh & $500 \pm 0$ & $1250 \pm 711$ & $43.3 \pm 16.9$ & $17.3 \pm 0.3$ \\
 & Tree & $500 \pm 0$ & $1150 \pm 77$ & $28.3 \pm 9.4$ & $20.2 \pm 3.4$ \\
 & Random & $500 \pm 0$ & $1408 \pm 363$ & $38.3 \pm 7.5$ & $17.5 \pm 1.1$ \\
 & $p$ & 1.00 & 0.003 & 0.011 & 0.90 \\
    \midrule
FrozenLake & Fully conn. & $0.971 \pm 0.001$ & $\mathbf{1018 \pm 298}$ & $51.8 \pm 7.0$ & $21.3 \pm 1.4$ \\
 & Ring & $0.973 \pm 0.002$ & $2380 \pm 1304$ & $34.8 \pm 13.3$ & $20.2 \pm 1.2$ \\
 & Star & $0.973 \pm 0.001$ & $1094 \pm 247$ & $33.7 \pm 11.2$ & $19.2 \pm 1.2$ \\
 & 2-D mesh & $0.971 \pm 0.001$ & $1993 \pm 1054$ & $40.3 \pm 4.0$ & $20.4 \pm 2.2$ \\
  & Tree & $\mathbf{1.000 \pm 0.000}$ & $1111 \pm 413$ & $21.0 \pm 15.6$ & $17.0 \pm 1.9$ \\
 & Random & $0.971 \pm 0.001$ & $1525 \pm 439$ & $\mathbf{54.9 \pm 1.9}$ & $18.7 \pm 3.3$ \\
 & $p$ & 0.16 & 0.009 & 0.017 & 0.17 \\
    \midrule
MountainCarC. & Fully conn. & $0.0 \pm 0.0$ & $\mathbf{520 \pm 7}$ & $49.2 \pm 2.0$ & $22.7 \pm 2.7$ \\
 & Ring & $\mathbf{60.3 \pm 18.1}$ & $1684 \pm 445$ & $48.9 \pm 20.5$ & $26.1 \pm 2.3$ \\
 & Star & $46.1 \pm 19.6$ & $769 \pm 236$ & $28.1 \pm 15.1$ & $29.5 \pm 5.0$ \\
 & 2-D mesh & $33.0 \pm 17.2$ & $1199 \pm 261$ & $45.9 \pm 8.9$ & $20.5 \pm 0.2$ \\
 & Tree & $0.0 \pm 0.0$ & $1281 \pm 302$ & $30.7 \pm 2.4$ & $27.0 \pm 5.8$ \\
 & Random & $32.8 \pm 16.8$ & $1138 \pm 31$ & $44.3 \pm 7.5$ & $26.9 \pm 2.2$ \\
 & $p$ & 0.16 & 0.001 & 0.053 & 0.21 \\
    \midrule
Walker2d & Fully conn. & $915 \pm 85$ & $\mathbf{584 \pm 104}$ & $\mathbf{58.1 \pm 11.1}$ & $21.7 \pm 2.7$ \\
 & Ring & $785 \pm 198$ & $1641 \pm 230$ & $55.1 \pm 13.7$ & $17.6 \pm 2.3$ \\
 & Star & $834 \pm 349$ & $860 \pm 410$ & $42.4 \pm 12.2$ & $21.4 \pm 2.3$ \\
 & 2-D mesh & $\mathbf{1042 \pm 302}$ & $1177 \pm 22$ & $51.3 \pm 16.1$ & $22.1 \pm 2.4$ \\
 & Tree & $728 \pm 39$ & $2350 \pm 1625$ & $34.3 \pm 3.3$ & $20.9 \pm 1.4$ \\
 & Random & $894 \pm 106$ & $1296 \pm 232$ & $48.2 \pm 15.6$ & $18.8 \pm 0.8$ \\
 & $p$ & 0.21 & 0.020 & 0.25 & 0.087 \\
    \bottomrule
  \end{tabular}
  }
\end{table}

\pgfplotstableread{
x fc ring star mesh tree rand
500 -217.7 -193.9 -143.3 -276.9 -149.2 -220.7
1000 -114.3 -118.7 -100.2 -116.3 -102.3 -135.7
1500 -88.02 -87.32 -88.69 -88.32 -85.21 -83.98
2000 -81.62 -81.41 -80.95 -81 -80.2 -81.81
2500 -79.72 -79.45 -77.84 -78.07 -78.8 -79.05
3000 -78.66 -77.6 -77.51 -77.26 -77.43 -77.6
3500 -76.96 -76.12 -76.52 -75.98 -76.63 -76.19
4000 -76.75 -76.12 -75.5 -75.82 -75.45 -75.58
4500 -76.65 -75.36 -75.26 -74.81 -75.29 -74.89
5000 -75.44 -75.1 -75.22 -74.66 -75.29 -74.56
5500 -74.94 -74.71 -75.22 -74.66 -75.26 -74.09
6000 -74.9 -74.71 -74.67 -74.66 -74.88 -74.09
6500 -74.44 -74.33 -74.53 -74.45 -74.32 -74
7000 -74.43 -73.62 -74.06 -74.45 -74.17 -74
7500 -74.04 -73.06 -74.06 -74.34 -74.17 -73.9
8000 -73.9 -73.06 -73.73 -74.09 -74.17 -73.65
8500 -73.68 -72.96 -73.73 -74.09 -73.44 -73.35
9000 -73.68 -72.95 -73.73 -74.09 -73.29 -73.35
9500 -73.68 -72.94 -73.73 -73.81 -73.29 -73.35
10000 -73.29 -72.94 -73.52 -73.72 -73.29 -73.19
}\curveAcrobot
\pgfplotstableread{
x fc ring star tree rand
500 476.3 480.5 483.2 483.4 481.6
1000 500 497.8 495 500 500
1500 500 500 499.7 500 500
2000 500 500 500 500 500
2500 500 500 500 500 500
3000 500 500 500 500 500
3500 500 500 500 500 500
4000 500 500 500 500 500
4500 500 500 500 500 500
5000 500 500 500 500 500
5500 500 500 500 500 500
6000 500 500 500 500 500
6500 500 500 500 500 500
7000 500 500 500 500 500
7500 500 500 500 500 500
8000 500 500 500 500 500
8500 500 500 500 500 500
9000 500 500 500 500 500
9500 500 500 500 500 500
10000 500 500 500 500 500
}\curveCP
\pgfplotstableread{
x fc ring star tree rand
500 0.8342 0.8066 0.8091 0.9394 0.8591
1000 0.9571 0.8495 0.9361 0.9394 0.9615
1500 0.9589 0.9672 0.9653 0.9592 0.963
2000 0.9677 0.9692 0.9684 0.9658 0.966
2500 0.97 0.9696 0.9691 0.966 0.9678
3000 0.9701 0.9701 0.9704 0.9689 0.9678
3500 0.9707 0.9712 0.9705 0.9689 0.968
4000 0.9711 0.9716 0.9711 0.9689 0.9689
4500 0.9711 0.9721 0.9712 0.9689 0.9697
5000 0.9711 0.9721 0.9712 0.9689 0.9697
5500 0.9711 0.9721 0.9712 0.9689 0.9697
6000 0.9711 0.9721 0.9712 0.9693 0.9699
6500 0.9714 0.9721 0.9715 0.9693 0.9708
7000 0.9714 0.9721 0.9716 0.9693 0.9711
7500 0.9714 0.9726 0.9716 0.9693 0.9711
8000 0.9714 0.9726 0.9718 0.9693 0.9711
8500 0.9714 0.9726 0.972 0.9704 0.9711
9000 0.9714 0.9726 0.972 0.9704 0.9711
9500 0.9714 0.9726 0.9722 0.9704 0.9711
10000 0.9714 0.9727 0.9728 0.9704 0.9713
}\curveFL
\pgfplotstableread{
x fc ring star tree rand
500 -0.0005111 22.49 2.047 -0.000747 -0.0005981
1000 -0.0004572 25.99 4.657 -0.000532 -0.0005246
1500 -0.0004555 28.24 12.23 -0.000456 -0.0004553
2000 -0.0004542 29.09 22.38 -0.0004548 18.16
2500 -0.0004536 31.38 30.36 -0.0004538 18.16
3000 -0.0004535 37.82 32.44 -0.0004535 25.43
3500 -0.0004534 37.89 34.02 -0.0004532 29.03
4000 -0.0004533 38.44 35.34 -0.000453 32.41
4500 -0.0004529 39.17 35.57 -0.0004529 32.41
5000 -0.0004529 39.49 37.24 -0.0004529 32.5
5500 -0.0004529 47.75 37.29 -0.0004529 32.62
6000 -0.0004528 52.57 37.57 -0.0004529 32.69
6500 -0.0004527 53.6 40.46 -0.0004529 32.82
}\curveMC
\newcommand{\topocurvesnomesh}[1]{%
  \addplot[tFC,   thick]                 table[x=x,y=fc]{#1};
  \addplot[tRing, thick, dashed]         table[x=x,y=ring]{#1};
  \addplot[tStar, thick, dotted]         table[x=x,y=star]{#1};
  \addplot[tTree, thick, densely dashed] table[x=x,y=tree]{#1};
  \addplot[tRand, thick, loosely dashed] table[x=x,y=rand]{#1};}
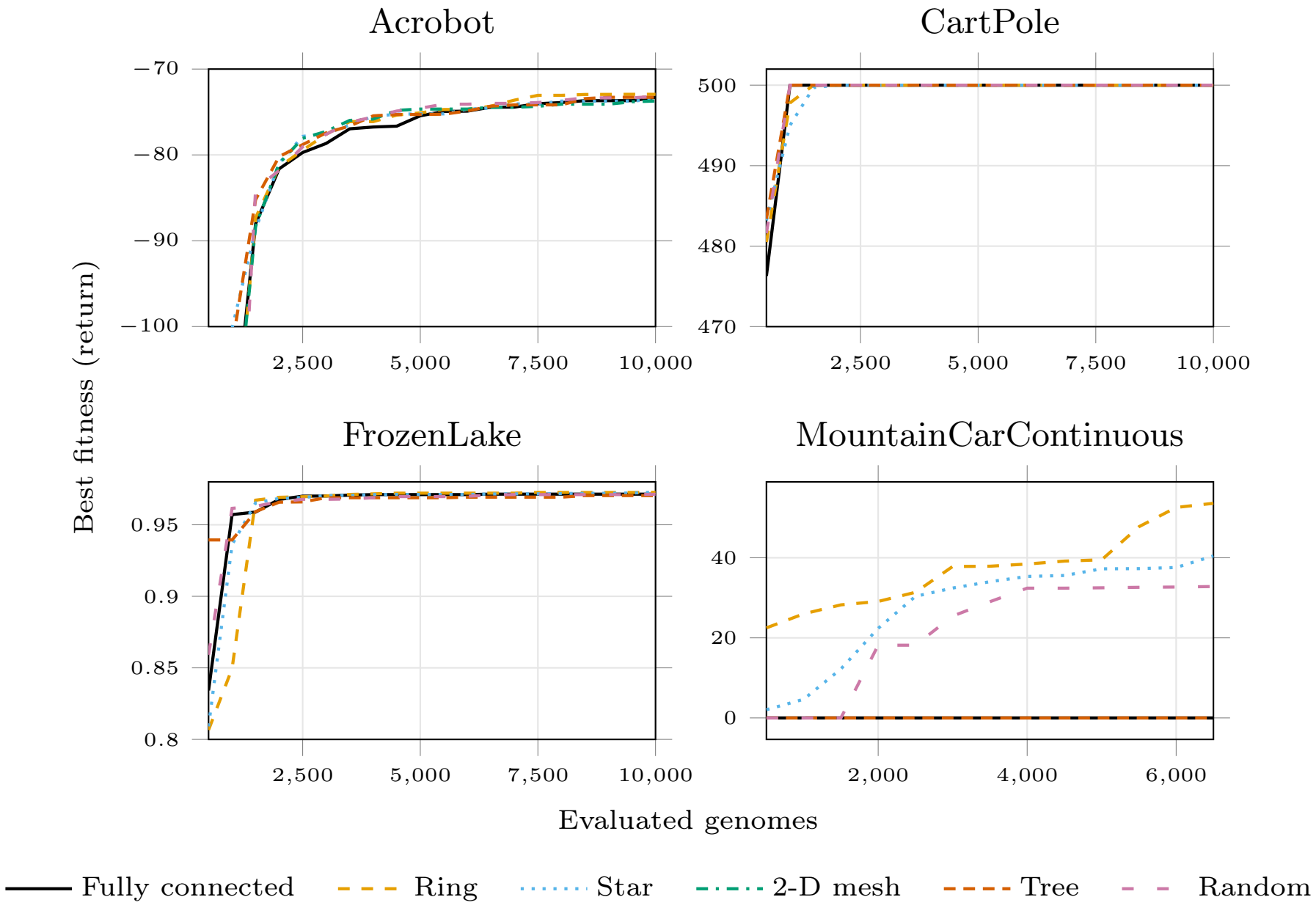
\begin{figure}[!htb]
  \centering
  \begin{tikzpicture}
    \begin{groupplot}[
        group style={group size=2 by 2, horizontal sep=10mm, vertical sep=14mm},
        width=0.46\textwidth, height=0.32\textwidth,
        ticklabel style={font=\tiny}, title style={font=\footnotesize},
        grid=major, grid style={gray!20}, tick align=outside,
        scaled x ticks=false, scaled y ticks=false,
        xmin=500, xmax=10000, xtick={2500,5000,7500,10000},
      ]
      \nextgroupplot[title={Acrobot}, ymin=-100, ymax=-70]
        \topocurves{\curveAcrobot}
      \nextgroupplot[title={CartPole}, ymin=470, ymax=502]
        \topocurvesnomesh{\curveCP}
      \nextgroupplot[title={FrozenLake}, ymin=0.80, ymax=0.98,
        yticklabel style={/pgf/number format/fixed, /pgf/number format/precision=2}]
        \topocurvesnomesh{\curveFL}
      \nextgroupplot[title={MountainCarContinuous}, xmax=6500,
        xtick={2000,4000,6000}]
        \topocurvesnomesh{\curveMC}
    \end{groupplot}
    \path (group c1r2.outer south) -- (group c2r2.outer south)
      node[midway, below, font=\scriptsize] {Evaluated genomes};
    \path (group c1r1.outer west) -- (group c1r2.outer west)
      node[midway, above, rotate=90, font=\scriptsize] {Best fitness (return)};
  \end{tikzpicture}

  \vspace{1mm}
  \pgfplotslegendfromname{topolegend}
  \caption{RL tasks: best fitness found so far against evaluated genomes, averaged over the runs of each topology on ten islands of ten (higher is better). MountainCarContinuous is shown up to 6500 genomes, the shortest budget of its runs.}
  \label{fig:rl-convergence}
\end{figure}

\subsection{Lineage Propagation and Evaluation Use (RQ2)}
\label{sec:res:dynamics}

\begin{table}[!htb]
  \centering
  \caption{Classification search dynamics, mean $\pm$ standard deviation over runs. UCI rows are pooled over four datasets, image rows over MNIST and Fashion-MNIST (ten runs per topology). Takeover: insertions until a new global best's descendants are on half of the islands. Reached: share of global bests whose descendants ever reach half of the islands. Inter: share of crossover children bred across islands. Stale, worse, dup.: share of all children discarded for each reason (\%). $p$: Kruskal--Wallis test across the six topologies.}
  \label{tab:res:dynamics}
  \footnotesize
  \setlength{\tabcolsep}{8pt}
  \resizebox{\textwidth}{!}{%
  \begin{tabular}{@{}lrrrrrr@{}}
    \toprule
    Topology & Takeover & Reached & Inter & Stale & Worse & Dup. \\
    \midrule
    \multicolumn{7}{@{}l}{\emph{UCI (15 workers)}} \\
    Fully conn. & $\mathbf{157 \pm 23}$ & $\mathbf{75.5 \pm 8.6}$ & $51.3 \pm 2.1$ & $2.4 \pm 0.2$ & $47.5 \pm 2.1$ & $4.4 \pm 1.1$ \\
    Ring        & $206 \pm 28$ & $72.7 \pm 9.8$  & $52.6 \pm 1.9$ & $2.5 \pm 0.2$ & $47.9 \pm 2.0$ & $4.3 \pm 0.9$ \\
    Star        & $200 \pm 40$ & $65.4 \pm 13.1$ & $49.2 \pm 1.8$ & $2.4 \pm 0.2$ & $46.5 \pm 1.9$ & $4.4 \pm 0.9$ \\
    2-D mesh & $209 \pm 41$ & $70.0 \pm 6.4$ & $51.8 \pm 1.9$ & $2.0 \pm 0.1$ & $46.1 \pm 2.4$ & $4.1 \pm 0.9$ \\
    Tree        & $226 \pm 51$ & $62.8 \pm 9.4$  & $52.0 \pm 2.5$ & $2.5 \pm 0.2$ & $46.2 \pm 2.1$ & $4.5 \pm 0.9$ \\
    Random      & $218 \pm 43$ & $68.9 \pm 10.1$ & $51.1 \pm 2.5$ & $2.4 \pm 0.1$ & $48.0 \pm 1.7$ & $3.9 \pm 0.7$ \\
    \midrule
    \multicolumn{7}{@{}l}{\emph{MNIST and Fashion-MNIST (143 workers)}} \\
    Fully conn. & $\mathbf{253 \pm 48}$ & $\mathbf{71.1 \pm 11.2}$ & $61.3 \pm 2.5$ & $29.3 \pm 0.4$ & $28.2 \pm 0.7$ & $1.5 \pm 0.4$ \\
    Ring        & $335 \pm 33$ & $57.2 \pm 16.9$ & $57.5 \pm 1.9$ & $28.3 \pm 0.6$ & $28.5 \pm 1.1$ & $1.8 \pm 0.6$ \\
    Star        & $314 \pm 62$ & $47.9 \pm 11.2$ & $51.9 \pm 6.1$ & $28.9 \pm 0.5$ & $28.3 \pm 1.2$ & $1.9 \pm 0.4$ \\
    2-D mesh    & $338 \pm 36$ & $62.9 \pm 8.5$  & $59.6 \pm 2.1$ & $28.6 \pm 0.4$ & $28.7 \pm 1.4$ & $1.5 \pm 0.6$ \\
    Tree        & $351 \pm 74$ & $45.2 \pm 13.6$ & $55.0 \pm 4.0$ & $28.8 \pm 0.5$ & $28.5 \pm 0.7$ & $1.6 \pm 0.4$ \\
    Random      & $341 \pm 79$ & $59.2 \pm 11.9$ & $57.0 \pm 3.1$ & $28.8 \pm 0.4$ & $28.3 \pm 0.9$ & $1.7 \pm 0.7$ \\
    $p$         & 0.008 & 0.001 & $<0.001$ & 0.006 & 0.72 & 0.37 \\
    \bottomrule
    \multicolumn{7}{@{}l}{\scriptsize UCI: six islands of 10. Image: six islands of 10 for every topology.}
  \end{tabular}
  }
\end{table}

In the fixed-hyperparameter runs pooled across topologies, an earlier global best was a parent or grandparent of 43--60\% of new bests on UCI tasks, 49--51\% on image tasks, and 23--37\% on RL tasks (Fig.~\ref{fig:gb-parents}). Across tasks, mutation of a single parent produced 58--85\% of new bests, and inter-island crossover produced 8--21\%.

\definecolor{gbCur}{HTML}{3F1B43}
\definecolor{gbAnc}{HTML}{CB1B4F}
\definecolor{gbOther}{HTML}{F6AB83}
\begin{figure}[t]
  \centering
  \scalebox{0.7}{%
  \begin{tikzpicture}
    \begin{axis}[
        xbar stacked, bar width=7pt, width=0.85\textwidth, height=0.72\textwidth,
        xmin=0, xmax=100, xlabel={Share of new global bests (\%)},
        xlabel style={font=\scriptsize}, ticklabel style={font=\scriptsize},
        ymin=0.4, ymax=14.6, ytick={1,2,3,4,5,7,8,10,11,12,13}, yticklabels={Walker2d,MountainCarC.,FrozenLake,CartPole,Acrobot,Fashion-MNIST,MNIST,Breast Cancer,Wine,Seeds,Iris},
        xmajorgrids, grid style={gray!20},
        legend style={font=\scriptsize, draw=none, at={(0.5,1.02)}, anchor=south, legend columns=3,
          /tikz/every even column/.append style={column sep=3mm}},
        legend image code/.code={\draw[#1, draw=none] (0cm,-0.08cm) rectangle (0.25cm,0.1cm);},
      ]
      \addplot[fill=gbCur, draw=none] coordinates {(17.0,1) (9.6,2) (6.2,3) (9.2,4) (11.6,5) (21.8,7) (25.5,8) (14.4,10) (19.7,11) (26.4,12) (25.9,13)};
      \addplot[fill=gbAnc, draw=none] coordinates {(19.6,1) (17.6,2) (17.1,3) (16.3,4) (24.6,5) (27.2,7) (25.8,8) (28.8,10) (29.1,11) (30.4,12) (33.8,13)};
      \addplot[fill=gbOther, draw=none] coordinates {(63.4,1) (72.8,2) (76.7,3) (74.5,4) (63.8,5) (51.0,7) (48.7,8) (56.8,10) (51.2,11) (43.2,12) (40.3,13)};
      \draw[gray!60] (axis cs:0,6.5) -- (axis cs:100,6.5) (axis cs:0,9.5) -- (axis cs:100,9.5);
      \node[font=\scriptsize\bfseries, anchor=west] at (axis cs:0,14) {UCI};
      \node[font=\scriptsize\bfseries, anchor=west] at (axis cs:0,9) {Image};
      \node[font=\scriptsize\bfseries, anchor=west] at (axis cs:0,6) {RL};
      \legend{Parent is current best, Earlier best within two generations, Other lineage}
    \end{axis}
  \end{tikzpicture}
  }
  \caption{Where new global bests come from, pooled over all topologies. Tasks are grouped into UCI, image and RL. In UCI and image classification, about half of new bests come from a recent best. In RL, most come from other lineages. 
  }
  \label{fig:gb-parents}
\end{figure}
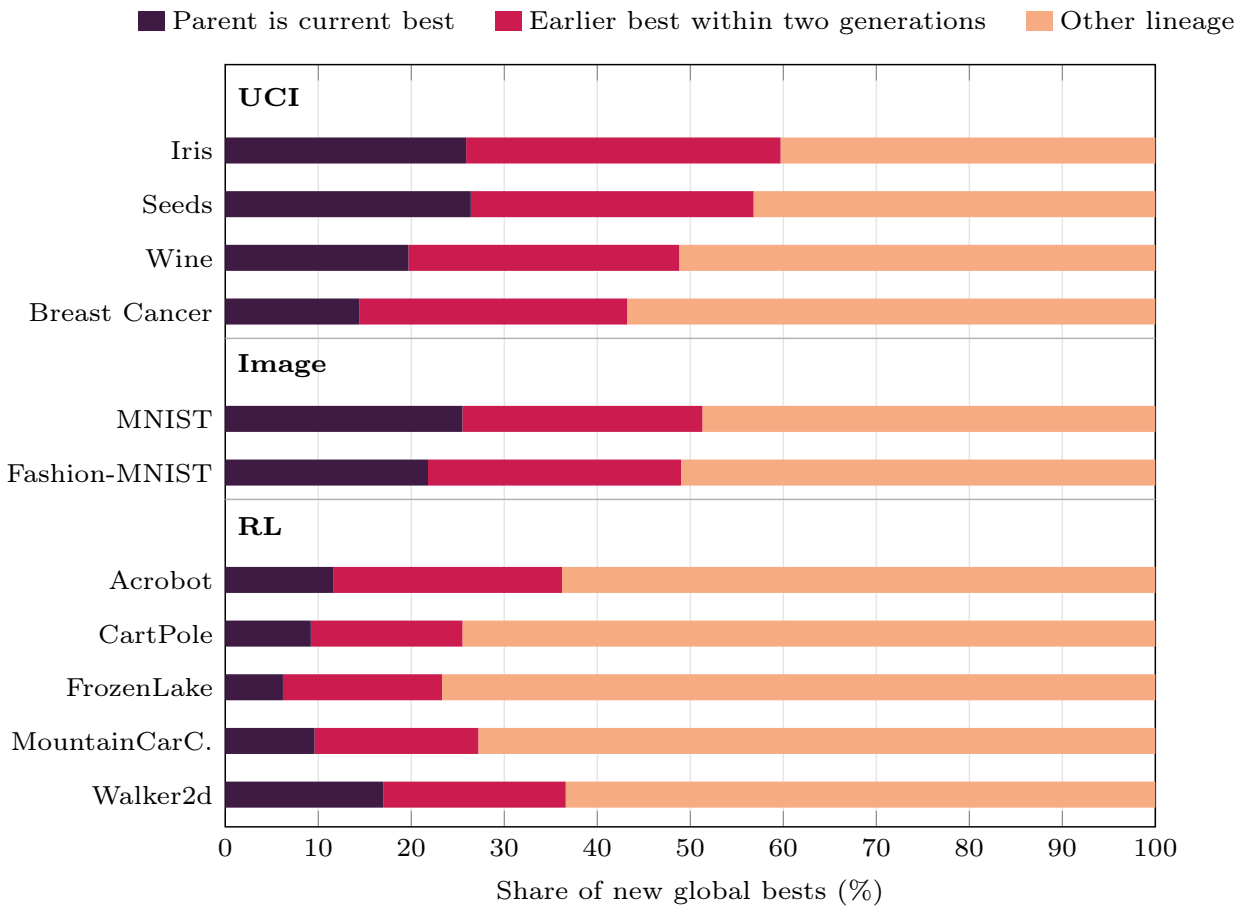

\begin{figure}[!htb]
  \centering
  \scalebox{0.9}{%
  \begin{tikzpicture}
    \begin{axis}[
        width=\textwidth, height=0.42\textwidth,
        ybar, bar width=2.6pt, ymin=0, ymax=500,
        symbolic x coords={Iris,Seeds,Wine,Breast Cancer,MNIST,Fashion-MNIST}, xtick=data,
        enlarge x limits=0.1,
        ylabel={Takeover time (insertions)}, ylabel style={font=\scriptsize},
        ticklabel style={font=\scriptsize},
        grid=major, grid style={gray!20}, xmajorgrids=false,
        error bars/y dir=both, error bars/y explicit,
        error bars/error bar style={line width=0.4pt, black!60},
        legend style={font=\tiny, draw=none, at={(0.5,1.02)}, anchor=south,
          legend columns=3, /tikz/every even column/.append style={column sep=2mm}},
        legend image code/.code={\draw[#1, draw=none] (0cm,-0.08cm) rectangle (0.22cm,0.1cm);},
      ]
      \addplot[fill=tFC,   draw=none] coordinates {(Iris,148.8) +- (0,8.1)  (Seeds,164.0) +- (0,36.5) (Wine,151.1) +- (0,28.7) (Breast Cancer,162.2) +- (0,10.2) (MNIST,251.6) +- (0,52.4) (Fashion-MNIST,255.3) +- (0,50.1)};
      \addplot[fill=tRing, draw=none] coordinates {(Iris,214.1) +- (0,27.7) (Seeds,196.9) +- (0,23.3) (Wine,186.5) +- (0,19.7) (Breast Cancer,227.3) +- (0,29.0) (MNIST,348.0) +- (0,38.5) (Fashion-MNIST,322.1) +- (0,22.7)};
      \addplot[fill=tStar, draw=none] coordinates {(Iris,208.6) +- (0,29.9) (Seeds,179.1) +- (0,33.7) (Wine,202.2) +- (0,35.1) (Breast Cancer,211.6) +- (0,57.8) (MNIST,290.4) +- (0,18.0) (Fashion-MNIST,338.2) +- (0,83.6)};
      \addplot[fill=tMesh, draw=none] coordinates {(Iris,231.4) +- (0,40.3) (Seeds,212.1) +- (0,18.9) (Wine,196.8) +- (0,47.0) (Breast Cancer,194.7) +- (0,52.3) (MNIST,339.8) +- (0,34.4) (Fashion-MNIST,337.1) +- (0,42.4)};
      \addplot[fill=tTree, draw=none] coordinates {(Iris,253.1) +- (0,65.2) (Seeds,209.2) +- (0,43.0) (Wine,231.4) +- (0,62.6) (Breast Cancer,212.2) +- (0,25.9) (MNIST,388.9) +- (0,97.6) (Fashion-MNIST,320.3) +- (0,33.3)};
      \addplot[fill=tRand, draw=none] coordinates {(Iris,213.7) +- (0,21.3) (Seeds,190.3) +- (0,46.3) (Wine,229.9) +- (0,52.5) (Breast Cancer,237.6) +- (0,44.2) (MNIST,369.5) +- (0,91.6) (Fashion-MNIST,313.4) +- (0,61.2)};
      \legend{Fully connected, Ring, Star, 2-D mesh, Tree, Random}
    \end{axis}
  \end{tikzpicture}
  }
  \caption{Takeover time: insertions until descendants of a new global best
    are held on at least half of the islands (median per run; mean and
    standard deviation over 10 runs). Lower means faster spread. UCI runs use six islands and 15 workers; MNIST and Fashion-MNIST runs use six islands and 143 workers.}
  \label{fig:takeover}
\end{figure}
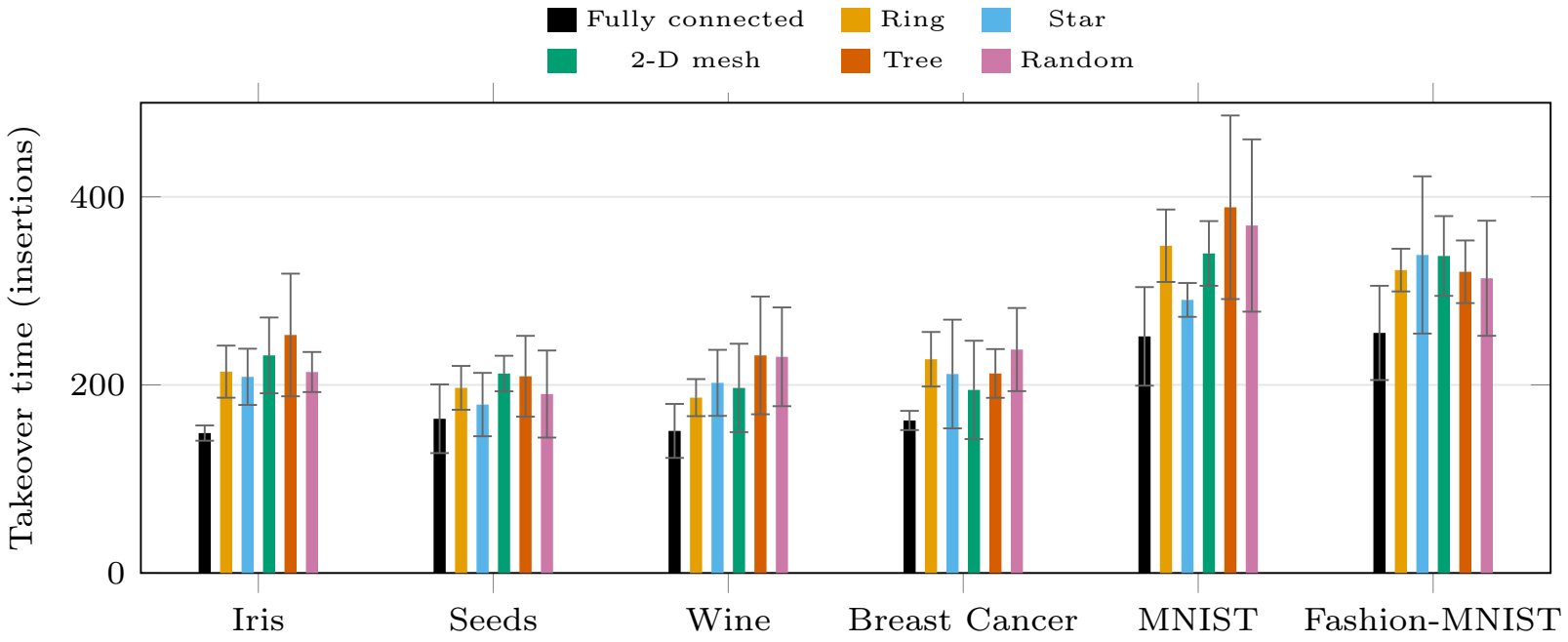

\paragraph{Spread of new best genomes.}
New best genomes spread fastest with full connectivity on every classification dataset (Fig.~\ref{fig:takeover}). On the UCI datasets, their descendants reached half the islands after $157\pm23$ insertions on average, compared with 200--226 for the sparse topologies (Table~\ref{tab:res:dynamics}). The image datasets showed the same pattern: $253\pm48$ insertions with full connectivity and 314--351 with the sparse topologies ($p=0.008$, Kruskal--Wallis). New bests also reached half the islands more often with full connectivity (71\%) than with the sparse topologies (45--63\%, $p=0.001$).

In the ten-island RL runs, spread times differed across topologies in all six environments ($p\leq0.020$). On Acrobot, reaching half the islands took $625\pm146$ insertions with full connectivity and $2001\pm1010$ with the tree. The star was faster than the ring in every environment. Shorter paths may help explain this pattern. Any two islands are at most two hops apart in the star and up to five hops apart in the ring. The topologies also differ in how many neighbors each island has, so the comparison cannot isolate the effect of path length.

\paragraph{Rejected children.}
A child becomes \emph{stale} if its target island goes extinct while it is still training. The search discards the child when it returns, unless it sets a new global best. On the UCI datasets, about half of all trained children were rejected because they were worse than every genome on their target island, and about 4\% were rejected as duplicates. For the other UCI topologies, stale children accounted for 2.4\% of evaluations and 3.1\% of training time. The six-island $2\times3$ mesh had a slightly lower share of stale evaluations (2.0\%). The image and RL experiments kept the island count fixed across topologies within each experiment. In the image runs, about 28\% of children were rejected for poor fitness and fewer than 2\% as duplicates. About 29\% were stale, accounting for roughly 30\% of training time. The stale share ranged from 28.3\% to 29.3\% across the six topologies. The image runs used 143 workers, compared with 15 for UCI. With more workers, more children can still be training when an island goes extinct, which may help explain the higher stale share in the image runs.

MountainCarContinuous is interesting in that, standing still returns about zero, and most runs never leave this optimum. Ring has the highest mean best fitness ($60.3 \pm 18.1$), while fully connected and tree topology cannot escape the local optima. Takeover differs strongly (Kruskal–Wallis test $p = 0.001$ at $alpha=0.05$): fully connected spreads a new best in $520 \pm 7$ insertions, against $769$ to $1684$ for the other topologies. Fast spread does not help here, since fully connected never escapes the local optima while ring, which moves the slowest, escapes most often.

\subsection{Interpretation and Limitations}
\label{sec:res:summary}


Full connectivity helped new best genomes spread faster on every classification dataset. The topology with the best average fitness at the end of the search, however, varied by task. Fast spread lets other islands build on a promising circuit sooner. On tasks with many local optima, slower spread may give islands more time to explore different circuit designs before one lineage becomes widespread. Tracking circuit diversity and the gates that descendants inherit could help test this idea. Few runs, uneven replication, and near-ceiling returns on some RL tasks make differences in final fitness hard to assess. We measured takeover time only for lineages that reached half the islands. Lineages discovered late had fewer insertions left to reach that threshold. A fixed follow-up window or a time-to-event analysis could account for this difference. We also used the same connections for crossover and for reseeding extinct islands. Varying those connections independently would help show how each process affects spread. Comparisons involving the six-island UCI mesh should account for any differences in island count or total population size. In RL, the connections may also affect how inherited training hyperparameters spread. Matching launch settings, evaluation budgets, and stopping criteria would make comparisons across runs easier to interpret.

\section{Conclusion}
\label{sec:conclusion}


In EXAQC, island connectivity determines which islands can supply parents for crossover and which can reseed an extinct island. Across classification and reinforcement learning tasks, descendants of a new best genome reached half the islands in the fewest insertions under full connectivity. They spread more slowly in sparser topologies, especially the tree. However, within the evaluation budgets we tested, we found no statistically significant differences in final fitness across topologies. Extinction restarts a stagnant island by replacing its population. Children that began training for the old population are usually discarded when they finish. In runs with 143 workers, stale children accounted for about 18\% of evaluations and 22\% of training time on the reinforcement learning tasks, and about 29\% of evaluations and 30\% of training time on the image tasks. These shares varied little across topologies. One way to reduce the cost would be to send fewer new children to islands that are close to extinction. Future experiments will match island counts and population sizes across topologies, vary the connections for crossover and reseeding independently, and evaluate selected circuits on held-out data. These comparisons would help identify when spreading a promising circuit quickly improves the search and when slower spread gives islands more time to explore different designs.

\section{Acknowledgments}
This research used CPU resources provided by Research Computing at Rochester Institute of Technology, and we thank the team for their support~\cite{rit-rc-services}. 


\subsubsection*{Statement of contributions.} A.B. designed the components for the problem. C.D. made adjustments, ran the experiments, analysed the results and wrote the first draft. A.B and E.F. supervised the work and revised the paper. All authors approved the final version and take full responsibility for its content.

\subsubsection*{Use of AI tools.} ChatGPT (OpenAI) was used to improve the language of Sections 1, 3 and 4. All AI-generated text and code were checked and edited by the authors. No AI tool was used to generate results, or produce references.

%
%

\bibliographystyle{splncs04}
\bibliography{refs,references_merged,refs_ppsn}

\end{document}